\documentclass[10pt,letterpaper,twocolumn]{article}
\usepackage[T1]{fontenc}
\usepackage{newtxtext,helvet,courier}
\usepackage[margin=0.75in,bottom=1in,columnsep=0.375in]{geometry}
\usepackage{amsmath,amssymb,graphicx}
\usepackage{multirow,array,booktabs,enumitem,caption,placeins}
\usepackage[flushleft]{threeparttable}
\usepackage[table]{xcolor}
\definecolor{rowcolor}{rgb}{0.898,0.949,0.969}
\usepackage[hyphens]{url}
\usepackage[authoryear,round]{natbib}
\setcitestyle{aysep={}}
\usepackage[hidelinks]{hyperref}
\hypersetup{pdftitle={GaussianTryOn: 2D Gaussian Splatting for Image-Based Virtual Try-On},pdfauthor={Xiangyu Mu, Haijun Zhang, Dongliang Zhou, Wandong Zhang, Zhao Zhang, Yahong Han}}
\usepackage{titlesec,balance}
\titleformat{\section}{\large\bfseries\centering}{}{0pt}{}
\titleformat{\subsection}{\normalsize\bfseries\raggedright}{}{0pt}{}
\titlespacing*{\section}{0pt}{2ex plus .5ex minus .2ex}{.7ex}
\titlespacing*{\subsection}{0pt}{1.8ex plus .5ex minus .2ex}{.7ex}
\setlist[itemize]{leftmargin=1.4em}
\title{\Large\bfseries GaussianTryOn: 2D Gaussian Splatting for Image-Based Virtual Try-On}
\author{\normalsize\bfseries Xiangyu Mu\textsuperscript{1},
    Haijun Zhang\textsuperscript{1}\thanks{Corresponding authors.},
    Dongliang Zhou\textsuperscript{2,3}\footnotemark[1],\\
    \normalsize\bfseries Wandong Zhang\textsuperscript{4},
    Zhao Zhang\textsuperscript{5},
    Yahong Han\textsuperscript{2}\\[5pt]
    \small \textsuperscript{1}Harbin Institute of Technology, Shenzhen, Guangdong, China\\
    \small \textsuperscript{2}School of Artificial Intelligence, Tianjin University, Tianjin, China\\
    \small \textsuperscript{3}Haihe Laboratory of Information Technology Application Innovation (HL-IT), Tianjin, China\\
    \small \textsuperscript{4}School of Artificial Intelligence and Robotics, Hunan University\\
    \small \textsuperscript{5}Hefei University of Technology\\
    \small 21B951013@stu.hit.edu.cn, hjzhang@hit.edu.cn, zhou-dongliang@outlook.com,\\
    \small wandongzhang@hnu.edu.cn, cszzhang@gmail.com, yahong@tju.edu.cn}
\date{}

\begin{document}

\maketitle

\begin{abstract}
Image-based virtual try-on (VTON) aims to synthesize a realistic image of a person wearing a target garment while faithfully preserving garment appearance and person identity. Existing methods mainly follow either warping-based or diffusion-based paradigms. Warping-based methods are highly sensitive to geometric misalignment, often producing artifacts around garment boundaries. In contrast, diffusion-based methods rely on computationally expensive iterative denoising and tend to lose fine-grained garment details due to latent-space generation. To address these limitations, we propose GaussianTryOn, a geometry-scaffolded render-and-refine framework that introduces 2D Gaussian splatting into image-based virtual try-on. Specifically, a coarse geometric scaffold first establishes explicit spatial correspondence, after which a progressive Gaussian rendering module accurately restores garment structures and textures. Subsequently, a lightweight region-gated refiner removes rendering artifacts and enhances local details, while multi-region supervision enables region-specific optimization. On VITON-HD and DressCode, GaussianTryOn is competitive with state-of-the-art methods and faster than diffusion-based approaches.
Code is available at \url{https://github.com/MML-Group/GaussianTryOn}.
\end{abstract}

\section{Introduction}
\begin{figure}[t]
    \centering
    \includegraphics[width=1\linewidth]{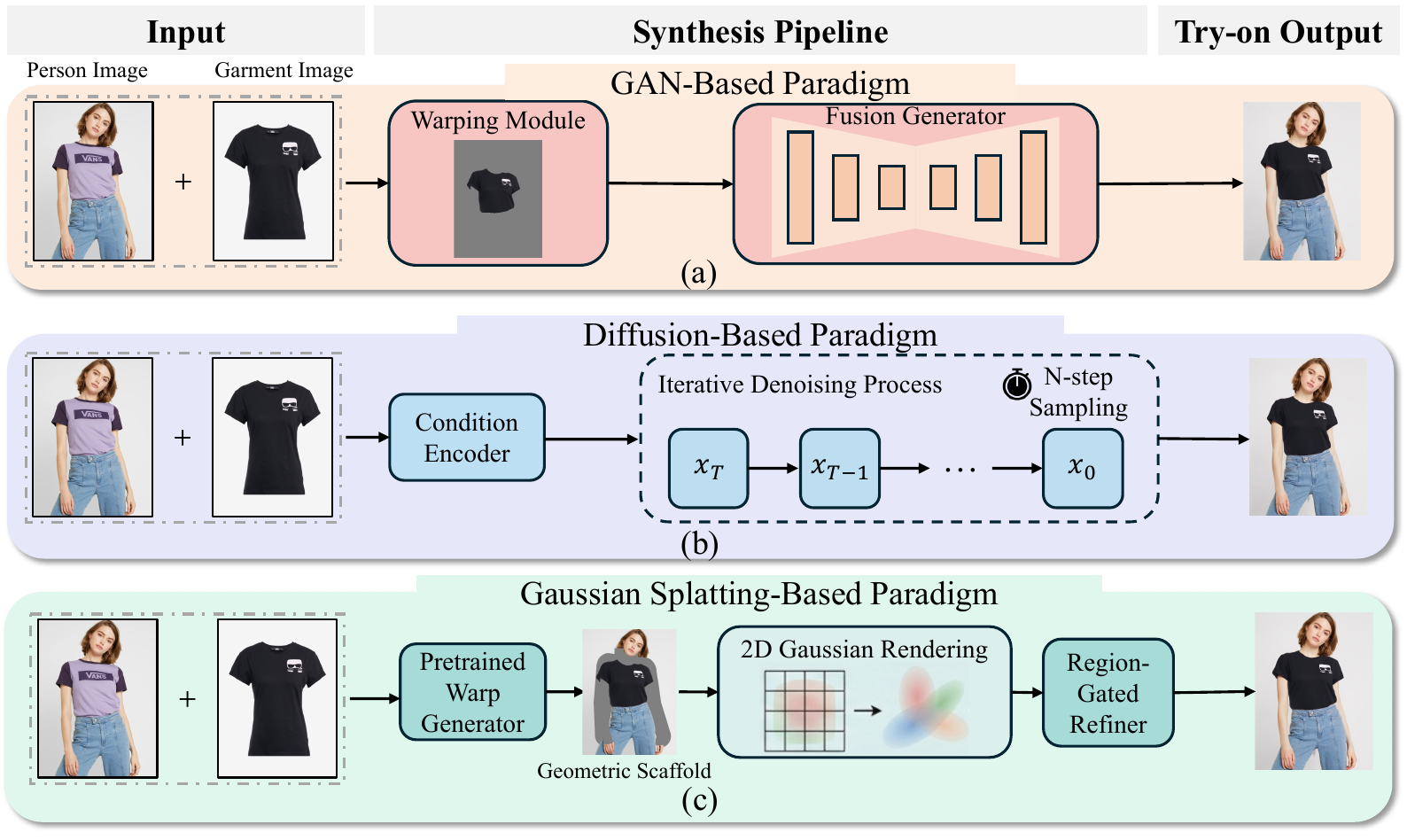}
    \caption{Three virtual try-on paradigms. (a) GAN-based warping can propagate alignment errors. (b) Diffusion can lose garment details and requires iterative denoising. (c) GaussianTryOn combines a geometric scaffold with rendering-based correction.}
    \label{fig:teaser}
\end{figure}

Image-based virtual try-on (VTON) aims to generate a photorealistic image of a person wearing a desired garment, given an image of the person and an in-shop image of the garment.
Existing VTON methods can be broadly categorized into two main paradigms: generative adversarial network (GAN)-based \citep{yang2020towards,choi2021viton,xie2023gp} and diffusion model-based \citep{kim2024stableviton,chong2025catvton,xu2025ootdiffusion} methods.
As illustrated in Fig. \ref{fig:teaser}(a), GAN-based VTON methods typically follow a warping-based pipeline. They synthesize the final result by integrating the warped garment and person-related features within a single generator network, trained with reconstruction and adversarial losses to enhance visual realism.
Several methods have explored this paradigm from different perspectives. For instance, ACGPN \citep{yang2020towards} introduces semantic layouts to guide occlusion-aware inpainting. Subsequently, VITON-HD \citep{choi2021viton} further pushes this paradigm toward high-resolution virtual try-on with a misalignment-aware synthesis pipeline that better preserves garment details. More recently, GP-VTON \citep{xie2023gp} strengthens this alignment through collaborative local-flow and global-parsing modeling. However, this paradigm is inherently sensitive to warping errors, resulting in blurred fine-grained details and visible artifacts around garment--body boundaries.
In contrast, as illustrated in Fig. \ref{fig:teaser}(b), diffusion model-based methods
 \citep{kim2024stableviton, zeng2024cat, chong2025catvton} have become the dominant paradigm for image-based virtual try-on.
These methods generate try-on images through an iterative conditional denoising process. To improve computational efficiency, representative methods, such as StableVITON~\citep{kim2024stableviton}, CatVTON~\citep{chong2025catvton}, and OOTDiffusion~\citep{xu2025ootdiffusion}, typically operate in a latent space. However, this compressed generation process compromises fine-grained garment details, such as logos and intricate textures. Moreover, even with accelerated samplers, such as denoising diffusion implicit model (DDIM)~\citep{song2021denoising}, multiple denoising steps are still required during inference.
These limitations motivate the exploration of a new paradigm that can preserve fine-grained garment details and achieve efficient inference.
3D Gaussian splatting (GS) \citep{kerbl20233d}
has recently emerged as a promising technique for visual representation and modeling, particularly in human reconstruction.
In particular, GS represents a scene as a set of explicit Gaussian primitives and synthesizes images through differentiable rasterization.
Inspired by its success, we revisit VTON from a rendering perspective and introduce a new 2D GS framework. As illustrated in Fig. \ref{fig:teaser}(c), we propose GaussianTryOn, a render-and-refine framework that leverages a geometric scaffold to provide explicit structural guidance during synthesis.

The proposed framework consists of three components: a geometric scaffold for structural guidance, a progressive 2D GS module for appearance correction, and a lightweight region-gated refiner for artifact suppression. Specifically, a pretrained warping module aligns the in-shop garment with the target person and composites it onto a clothing-agnostic image to construct the scaffold. Unlike existing 2D GS methods designed for general image representation and inpainting~\citep{zhang2024gaussianimage,li20252d}, VTON requires simultaneous preservation of global garment structure and fine-grained appearance. We therefore organize Gaussian primitives at progressively finer spatial granularities, allowing large-patch Gaussians to correct coarse structures and smaller-patch Gaussians to recover localized textures and high-frequency details. Since Gaussian rendering alone may leave residual artifacts in challenging regions, a region-gated refiner further improves garment details and garment--body transitions. It receives no additional garment appearance input and thus acts only as a residual corrector. We additionally introduce multi-region supervision to provide spatially specialized optimization for garment interiors, boundaries, neighboring body regions, and surrounding context. Experiments on VITON-HD~\citep{choi2021viton} and DressCode~\citep{morelli2022dress} show that GaussianTryOn achieves state-of-the-art results among standard-input methods while avoiding iterative denoising and retaining efficient feed-forward inference.

The main contributions are summarized as follows:
\begin{itemize}[topsep=0.3pt, itemsep=0.3pt, parsep=0.3pt, partopsep=0.3pt]

\item We propose a Gaussian splatting-based framework for VTON. It formulates VTON as a geometry-scaffolded render-and-refine process, decoupling alignment from appearance rectification. To our knowledge, this is the first attempt to explore 2D Gaussian splatting for this task.

\item We propose a 2D GS module with progressive Gaussian primitives for controllable local correction. It progressively recovers coarse structures and refines fine details.

\item We design a lightweight region-gated refiner to suppress residual artifacts from Gaussian rendering. It improves region-specific details with explicit spatial guidance.

\item We introduce a multi-region supervision strategy for the try-on area. It decomposes the area into functionally specialized regions and applies region-aware optimization to each region, together with a warp-anchored reconstruction objective that prevents shortcut learning around residual misalignment.
\end{itemize}

\section{Related Work}
Our work is related to two research areas: image-based virtual try-on and Gaussian splatting for renderable representations. We briefly review the relevant studies in this section.

\textbf{Image-Based Virtual Try-On.}
Existing image-based VTON methods can be broadly categorized into warping-based feed-forward approaches and diffusion-based approaches.
Early methods establish a two-stage pipeline that first aligns the in-shop garment with a clothing-agnostic person representation and then synthesizes the final try-on image. Representative techniques improve this pipeline through geometric matching, appearance flow, semantic parsing, context modeling, and global--local alignment~\citep{han2018viton,wang2018toward,han2019clothflow,chopra2021zflow,yang2020towards,ge2021parser,fele2022c,he2022style,choi2021viton,xie2023gp}. Although efficient, these methods remain sensitive to warping errors, often producing artifacts or blurred garment details.
Recent diffusion-based methods leverage pretrained generative priors to significantly improve synthesis quality~\citep{zhu2023tryondiffusion,morelli2023ladi,gou2023taming,kim2024stableviton,yang2024texture,choi2024improving,zeng2024cat,chong2025catvton,xu2025ootdiffusion,zhang2025boow,li2025enhancing,li2026refton}. Despite continuous improvements in garment conditioning, reference guidance, and inference acceleration, they still rely on iterative denoising and may reconstruct rather than faithfully preserve intricate garment textures. In contrast, our method formulates VTON as a geometry-scaffolded render-and-refine process based on explicit Gaussian rendering.

\textbf{Gaussian Splatting.}
Gaussian splatting has recently become an efficient explicit representation for differentiable rendering. Starting from 3D Gaussian splatting~\citep{kerbl20233d}, subsequent studies extend Gaussian primitives to surface reconstruction~\citep{huang20242d}, image representation~\citep{zhang2024gaussianimage,waczynska2024mirage,zhu2025large}, and virtual try-on or human editing in 3D space~\citep{chen2024gaussianvton,he2025vton}. Unlike these methods, which mainly target multi-view reconstruction or 3D human modeling, our work investigates image-space Gaussian rendering for single-view virtual try-on. By combining a warped-garment scaffold with progressive Gaussian primitives, our framework achieves localized appearance correction while preserving efficient feed-forward inference.

\section{GaussianTryOn Framework}
In this section, we present the overall framework, the proposed rendering and refinement modules, and the training objectives.

\begin{figure*}[t]
    \centering
    \includegraphics[width=1\linewidth]{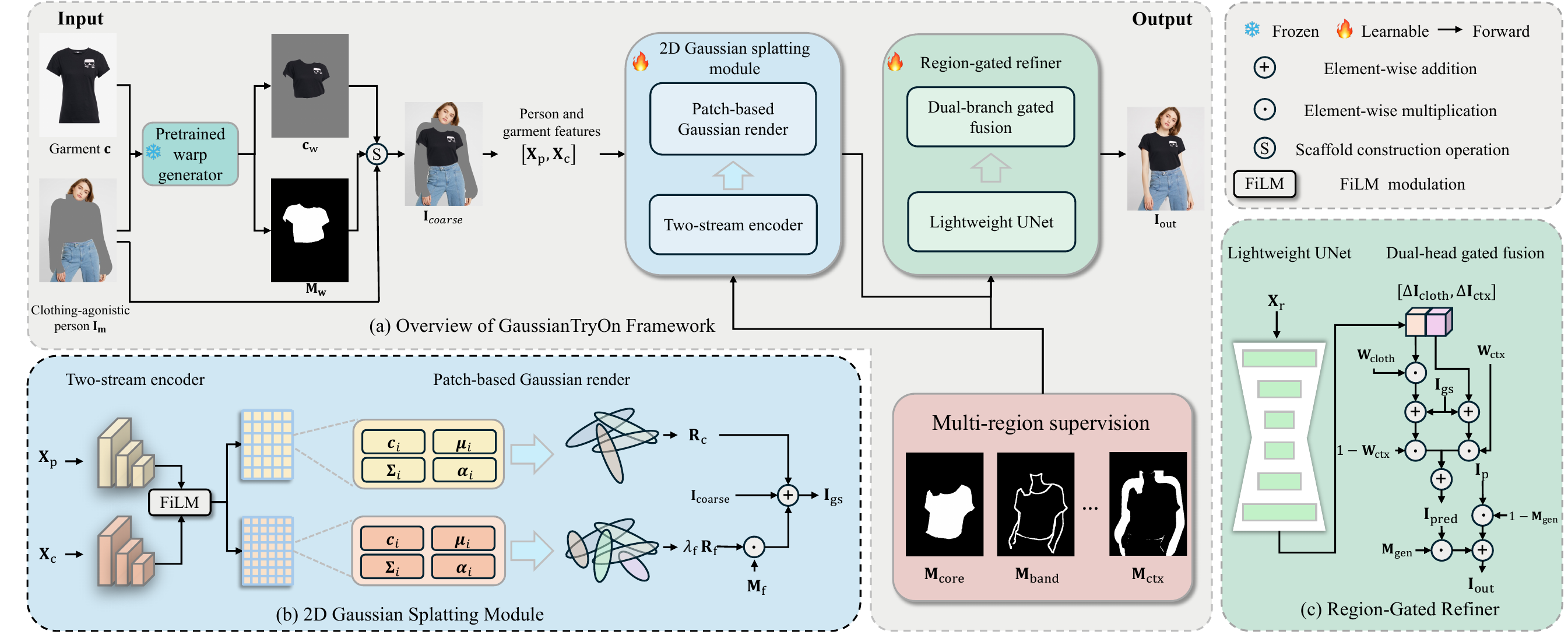}
    \caption{Overview of the proposed framework. A pretrained warping module provides the warped garment prior $\mathbf{c}_\text{w}$ and mask $\mathbf{M}_{\text{w}}$, which are combined with the clothing-agnostic person image $\mathbf{I}_{\text{m}}$ to construct a coarse scaffold $\mathbf{I}_{\text{coarse}}$. Conditioned on person features, garment features, and structured region masks, the proposed 2D GS module performs coarse-to-fine patch-based Gaussian rendering to obtain the intermediate prediction $\mathbf{I}_{\text{gs}}$. A lightweight region-gated refiner further enhances garment details and cleans boundaries through dual-head residual prediction followed by region-gated fusion, producing the final try-on result. Meanwhile, multi-region supervision decomposes the editable area into core, boundary-band, expanded-support, and context regions to guide texture preservation and boundary regularization.}
    \label{fig:framework}
\end{figure*}

\subsection{Problem Formulation}
Image-based virtual try-on can be viewed as a conditional image synthesis task.
It requires preserving the target person's identity and pose while transferring the appearance of a desired in-shop garment.
Given a target person image $\mathbf{I}_{\text{p}}$ and an in-shop garment image $\mathbf{c}$, the task aims to synthesize a realistic try-on result $\mathbf{I}_{\text{out}}$ that faithfully transfers the garment's appearance.
Formally, this task can be defined as learning a mapping $\mathcal{F}:(\mathbf{I}_{\text{p}}, \mathbf{c}) \mapsto \mathbf{I}_{\text{out}}$.
The goal of this task is to produce photorealistic try-on images while preserving the target person's identity, pose, and garment details. In addition, efficiency is also important for practical deployment.

\subsection{Overview of Our Proposed Framework}
To address the efficiency--fidelity trade-off in existing VTON methods, we propose GaussianTryOn, a render-and-refine framework built upon 2D GS. As illustrated in Fig. \ref{fig:framework}, the pipeline begins with a pretrained warping stage that provides a coarse garment scaffold. Based on this prior, the 2D GS module shown in Fig. \ref{fig:framework}(b) uses a two-stream encoder to fuse person and garment features. It then performs coarse-to-fine patch-wise Gaussian rendering for explicit appearance correction. The rendered results are further refined by the lightweight region-gated refiner shown in Fig. \ref{fig:framework}(c) through dual-head gated fusion. During training, we introduce a multi-region supervision strategy to preserve garment textures, regularize boundaries, and improve local consistency. Details are provided below.

\subsection{2D Gaussian Splatting Module}
\label{2DGS}
The goal of the 2D GS module is to transform the warped garment prior into a spatially controllable correction process.
Instead of directly treating the warped result as the final output, we use it as a geometric scaffold and appearance prior to guide residual rendering.
In particular, a pretrained warping module first predicts a coarse aligned garment $\mathbf{c}_{\text{w}}$ and its mask $\mathbf{M}_{\text{w}}$. We composite it with the clothing-agnostic person image to obtain an initial scaffold:
\begin{equation}
\mathbf{I}_{\text{coarse}} = \mathbf{I}_{\text{m}} \odot (1-\tilde{\mathbf{M}}_{\text{w}}) + \mathbf{c}_{\text{w}} \odot \tilde{\mathbf{M}}_{\text{w}},
\end{equation}
where $\tilde{\mathbf{M}}_{\text{w}}$ denotes a smoothed version of the warped garment mask and `$\odot$' denotes an element-wise multiplication.
Compared with a hard binary mask, this design reduces boundary artifacts and provides a smoother initialization for subsequent correction.
The GS module transforms the warped-garment scaffold into a spatially controllable appearance-correction process. Unlike conventional generators that directly decode dense RGB pixels, our module represents the corrections using localized Gaussian primitives defined on the target image plane. Since image-based VTON does not involve multi-view rendering, we employ image-space Gaussian splatting without depth ordering or visibility modeling.

We first organize the rendering conditions into person and garment streams.
The input to the person stream, denoted by $\mathbf{X}_{\mathrm{p}}$, contains the scaffold $\mathbf{I}_{\mathrm{coarse}}$, the clothing-agnostic person image $\mathbf{I}_{\mathrm{m}}$, pose guidance $\mathbf{p}$, the generation mask $\mathbf{M}_{\mathrm{gen}}$, and the context mask $\mathbf{M}_{\mathrm{ctx}}$. The input to the garment stream, denoted by $\mathbf{X}_{\mathrm{c}}$, contains the masked warped garment $\mathbf{c}_{\mathrm{w}}$, its mask $\mathbf{M}_{\mathrm{w}}$, and the core, boundary, and expanded-support masks. Two ResNet encoders extract multi-scale features, and the garment features modulate the person features through FiLM transformations. In addition, a lightweight garment adapter extracts deformation-free appearance features from the original in-shop garment to guide fine-scale rendering.
For each scale, the network predicts Gaussian primitives
\begin{equation}
\Theta=\{(\boldsymbol{\mu}_{i},\boldsymbol{\Sigma}_{i},
\alpha_{i},\mathbf{c}_{i})\}_{i=1}^{N},
\end{equation}
where $\boldsymbol{\mu}_{i}$, $\boldsymbol{\Sigma}_{i}$, $\alpha_{i}$, and $\mathbf{c}_{i}$ denote the center, covariance, opacity, and residual RGB coefficient of the $i$-th primitive. $N$ denotes the number of Gaussian primitives.
Given a 2D pixel coordinate $\mathbf{x}$, the contribution of a Gaussian primitive is
\begin{equation}
\label{eq:gaussian_kernel}
g_{i}(\mathbf{x})=
\alpha_{i}
\exp\left[
-\frac{1}{2}
(\mathbf{x}-\boldsymbol{\mu}_{i})^{\top}
\boldsymbol{\Sigma}_{i}^{-1}
(\mathbf{x}-\boldsymbol{\mu}_{i})
\right].
\end{equation}
The coarse branch operates on larger patches and predicts a coverage-normalized residual
$\mathbf{R}_{\text{c}}=\mathbf{U}_{\text{c}}/(A_{\text{c}}+\epsilon)$, where $\mathbf{U}_{\text{c}}$ denotes the accumulated weighted residual color, while $A_{\text{c}}$ represents the accumulated Gaussian coverage at each pixel. $\epsilon$ is a small constant for numerical stability. The fine branch uses smaller patches and directly predicts the bounded additive field $\mathbf{R}_{\text{f}}=\mathbf{U}_{\text{f}}$. Its correction is restricted to the garment and transition regions through $\mathbf{M}_{\text{f}}$. The final Gaussian-rendered prediction is
\begin{equation}
\label{eq:gaussian_output}
\mathbf{I}_{\text{gs}} = \mathbf{I}_{\text{coarse}} +\mathbf{R}_{\text{c}} + \mathbf{R}_{\text{f}}\odot\mathbf{M}_{\text{f}}.
\end{equation}
In this coarse-to-fine formulation, the coarse branch corrects broad appearance inconsistencies, while the fine branch focuses on garment textures and garment--body transitions.

\begin{figure}[t]
    \centering
    \includegraphics[width=1\linewidth]{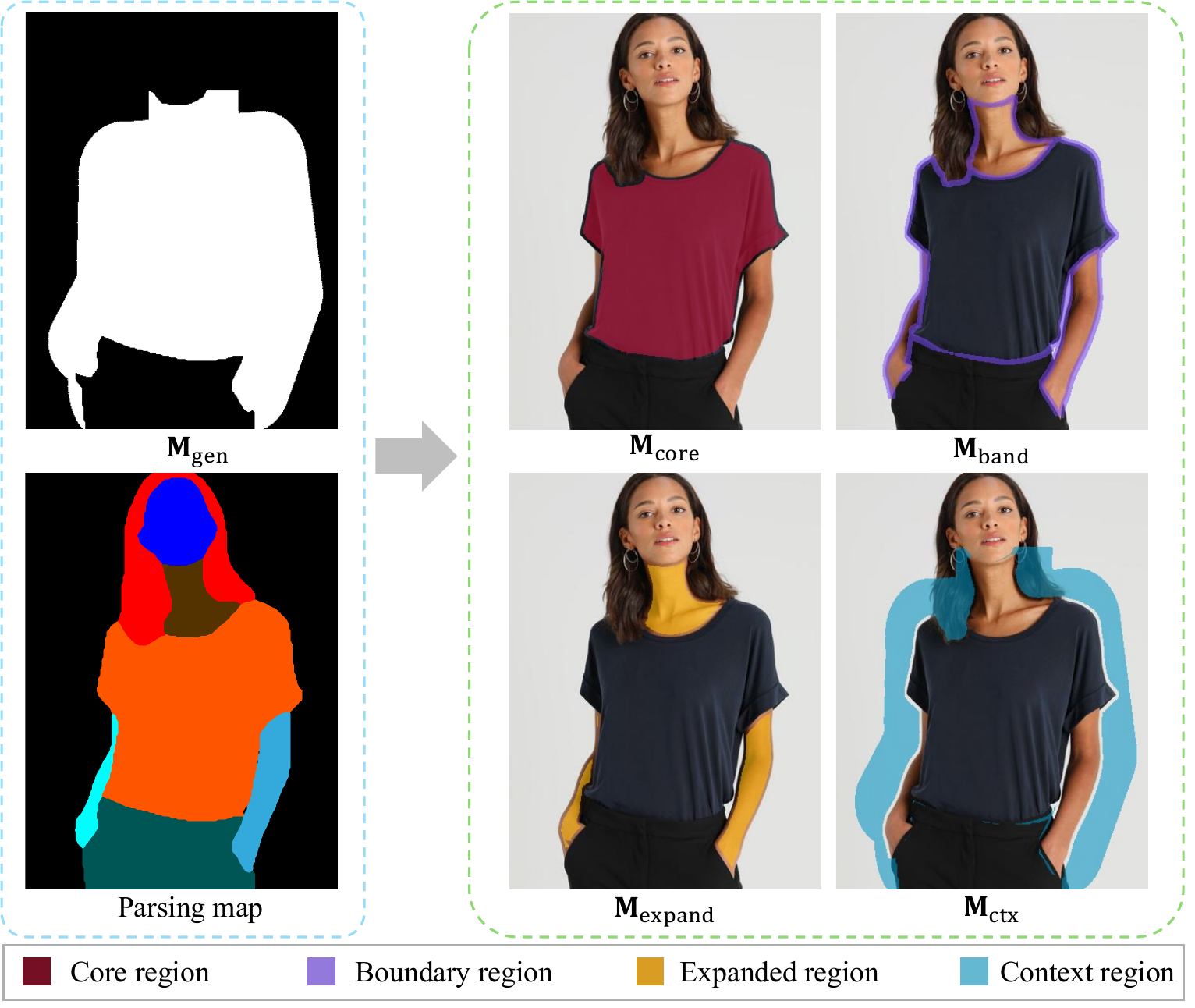}
    \caption{Illustration of the proposed multi-region decomposition. The editable synthesis area is partitioned into four mutually exclusive regions with different semantic roles. The core region $\mathbf{M}_{\text{core}}$ preserves garment appearance and texture; the boundary band $\mathbf{M}_{\text{band}}$ models garment--body transitions; the expanded region $\mathbf{M}_{\text{expand}}$ covers neighboring body regions requiring appearance completion; and the context region $\mathbf{M}_{\text{ctx}}$ is used for artifact suppression. The regions are overlaid on the person image for visualization.}
    \label{fig:regions}
\end{figure}

\subsection{Region-Gated Refiner}
Although the rendering stage provides explicit corrections, it may still lack high-frequency details in challenging cases. To address this, we introduce a lightweight region-gated refiner $\mathcal{F}_{\text{ref}}$ that enhances texture quality and garment--body integration.
Concretely, the refiner consists of a lightweight UNet with two residual output heads and a region-gated fusion module.
Given $\mathbf{X}_{\text{r}}$, the shared UNet predicts a garment-oriented residual and a context-oriented residual.
We define the input as $\mathbf{X}_{\text{r}}$, which concatenates $\mathbf{I}_{\text{gs}}$, pose guidance $\mathbf{p}$, the generation mask $\mathbf{M}_{\text{gen}}$, a garment-region indicator $\mathbf{M}_{\text{cloth}}$, the context mask $\mathbf{M}_{\text{ctx}}$, and the warped garment mask $\mathbf{M}_{\text{w}}$.
Notably, $\mathbf{X}_{\text{r}}$ contains no garment color information other than $\mathbf{I}_{\text{gs}}$.
This design prevents the refiner from bypassing the Gaussian renderer through direct garment-RGB copying. Consequently, the 2D GS module remains the primary source of garment appearance, while the refiner is restricted to local residual enhancement and
artifact correction.
Based on this input, the refiner predicts two residuals:
\begin{equation}
(\Delta \mathbf{I}_{\text{cloth}}, \Delta \mathbf{I}_{\text{ctx}})=\mathcal{F}_{\text{ref}}(\mathbf{X}_{\text{r}}),
\end{equation}
where $\Delta \mathbf{I}_{\text{cloth}}$ enhances garment appearance and $\Delta \mathbf{I}_{\text{ctx}}$ cleans transition regions.
We apply these corrections through the region-gated refiner illustrated in Fig. \ref{fig:framework}(c). Specifically, the garment-oriented branch first injects $\Delta \mathbf{I}_{\text{cloth}}$ into the Gaussian-rendered prediction $\mathbf{I}_{\text{gs}}$ under the control of the garment gate weight $\mathbf{W}_{\text{cloth}}$, so that appearance enhancement is concentrated in garment-related regions. In parallel, the context-oriented branch uses the context gate weight $\mathbf{W}_{\text{ctx}}$ to activate $\Delta \mathbf{I}_{\text{ctx}}$ around transition and surrounding context regions for artifact cleanup. The two branches are then fused in a spatially complementary manner, where the non-context area is dominated by the garment-enhanced prediction, while the context area is corrected by the context branch. We denote the output of the region-gated refiner by $\mathbf{I}_{\text{pred}}$. $\mathbf{W}_{\text{cloth}}$ and $\mathbf{W}_{\text{ctx}}$ denote the garment and context gates derived from the input region masks, respectively.
In practice, $\mathbf{W}_{\text{ctx}}$ is derived from the context mask $\mathbf{M}_{\text{ctx}}$, while $\mathbf{W}_{\text{cloth}}$ is derived from a softly dilated version of the warped garment mask $\mathbf{M}_{\text{w}}$, so that editable gaps not covered by the warped garment (e.g., between the torso and arms) are automatically routed to the context branch.
This gating mechanism ensures that garment correction is concentrated in garment-related areas, while context cleanup handles the surrounding transition zones.
Finally, pixels outside the editable region are explicitly copied from the original person image:
\begin{equation}
\mathbf{I}_{\text{out}} = \mathbf{I}_{\text{pred}}\odot\mathbf{M}_{\text{gen}} + \mathbf{I}_{\text{p}}\odot(1-\mathbf{M}_{\text{gen}}),
\end{equation}
where $\mathbf{M}_{\text{gen}}$ denotes the complete generation mask. In practice, a softly feathered variant can be used during compositing to smooth the outer boundary.
By employing this region-gated refinement process, the garment branch is dedicated to recovering high-frequency appearance details and intricate local patterns.
Concurrently, the context branch mitigates artifacts along transition boundaries while strictly preserving the integrity of unedited regions.
Consequently, the final try-on synthesis delivers superior garment fidelity and seamless spatial integration with the target person.

\subsection{Multi-Region Supervision}
\label{multi-region}
In general, different spatial areas in the try-on region play distinct roles during synthesis. We therefore introduce a multi-region supervision strategy that combines semantic region decomposition with morphological boundary construction. Based on the editable try-on region and the human parsing result, we partition the synthesis area into four disjoint regions, as illustrated in Fig. \ref{fig:regions}: (i) a core region $\mathbf{M}_{\text{core}}$ covering the garment interior away from transition boundaries for appearance and texture preservation; (ii) a boundary band $\mathbf{M}_{\text{band}}$ covering transitions between the garment, body, and surrounding context; (iii) an expanded region $\mathbf{M}_{\text{expand}}$ mainly covering editable body regions adjacent to the garment, such as the neck and arms; and (iv) a context region $\mathbf{M}_{\text{ctx}}$ covering the remaining editable area for artifact suppression.
These regions define region-specific supervision. $\mathbf{M}_{\text{core}}$ emphasizes fine texture preservation, while $\mathbf{M}_{\text{band}}$ and $\mathbf{M}_{\text{ctx}}$ focus on boundary regularization and artifact suppression.
We further define the coarse supervision map $\mathbf{W}_{\text{c}}$ as a weighted combination of the core, boundary, and expanded regions, with progressively decreasing weights from the garment interior toward the surrounding regions. The high-frequency gate $\mathbf{M}_{\text{f}}$ covers the garment region together with its transition band, guiding the fine Gaussian branches to concentrate on garment appearance and local boundaries. In addition, a gradient-based texture proxy mask $\mathbf{M}_{\text{tex}}$ is computed within the warped garment support to strengthen supervision over high-frequency patterns and fine garment details.
This decomposition provides explicit spatial priors for region-aware optimization in the subsequent training process.

\subsection{Training Objectives}
We optimize the framework with the following objective:
\begin{equation}
\mathcal{L}_{\mathrm{total}}= \mathcal{L}_{\mathrm{rec}} + \mathcal{L}_{\mathrm{gs}}  +\lambda_{1}\mathcal{L}_{\mathrm{perc}} + \lambda_{2}\mathcal{L}_{\mathrm{adv}},
\end{equation}
where $\lambda_1$ and $\lambda_2$ balance the perceptual and adversarial losses, respectively. $\mathcal{L}_{\mathrm{rec}}$ is a region-weighted masked $\ell_1$ loss between $\mathbf{I}_{\text{out}}$ and the warp-anchored target
$\mathbf{I}_{\text{tgt}}=\mathbf{I}_{\text{gt}}\odot(1+\mathbf{M}_{\text{w}})$, where $\mathbf{I}_{\text{gt}}$ is the ground-truth try-on image.
By reproducing the warped garment within $\mathbf{M}_{\text{w}}$, this objective discourages the network from concealing residual misalignment through learned blurring.
$\mathcal{L}_{\mathrm{gs}}$ supervises $\mathbf{I}_{\text{gs}}$ using reconstruction and Gaussian regularization terms.
$\mathcal{L}_{\mathrm{perc}}$ denotes the learned perceptual image patch similarity (LPIPS) \citep{zhang2018unreasonable} loss, and $\mathcal{L}_{\mathrm{adv}}$ is an ROI-based PatchGAN objective~\citep{isola2017image} for improving local realism.

\section{Experiments}
In this section, we present the implementation details, comparisons with state-of-the-art methods, and ablation studies.

\begin{figure*}[t]
    \centering
    \includegraphics[width=1\linewidth]{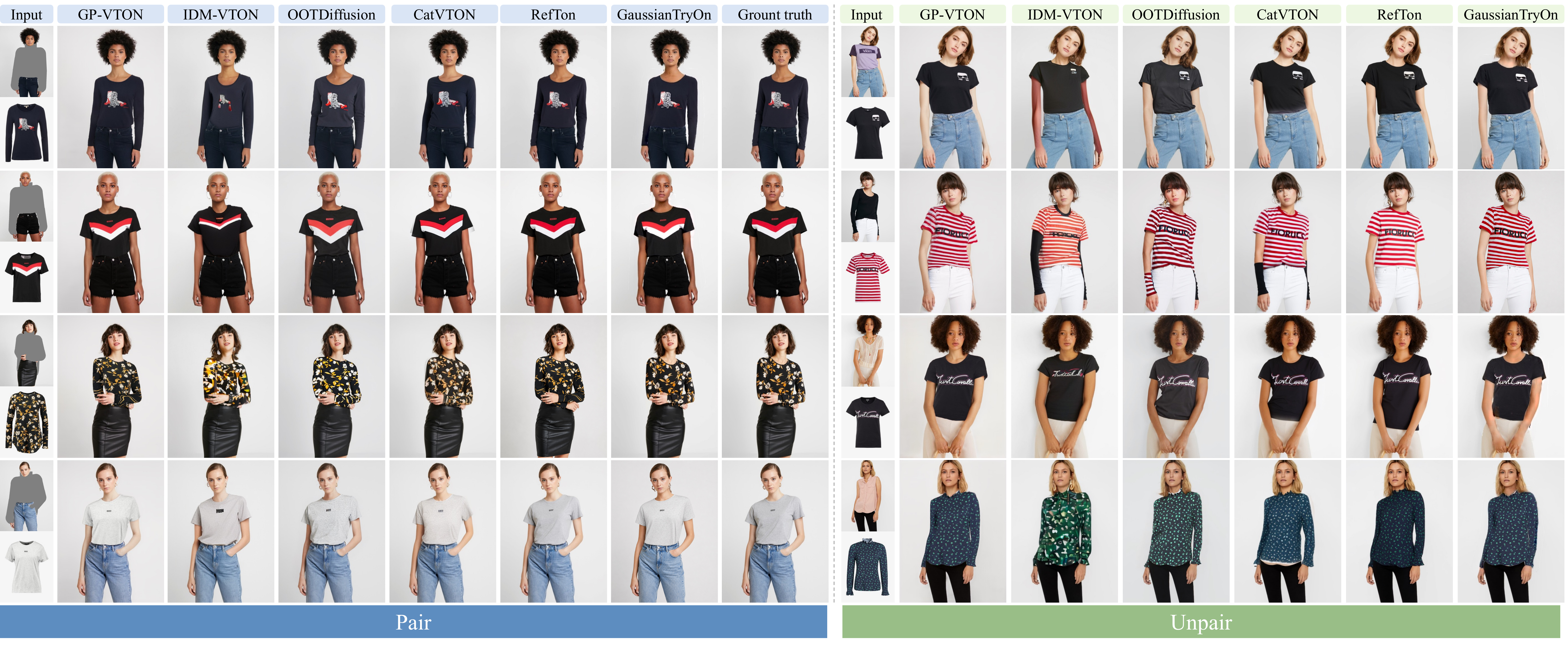}
    \caption{Qualitative comparison with VTON methods on the paired and unpaired settings of VITON-HD.}
    \label{fig:vitonhd}
\end{figure*}

\begin{figure}[t]
    \centering
    \includegraphics[width=1\linewidth]{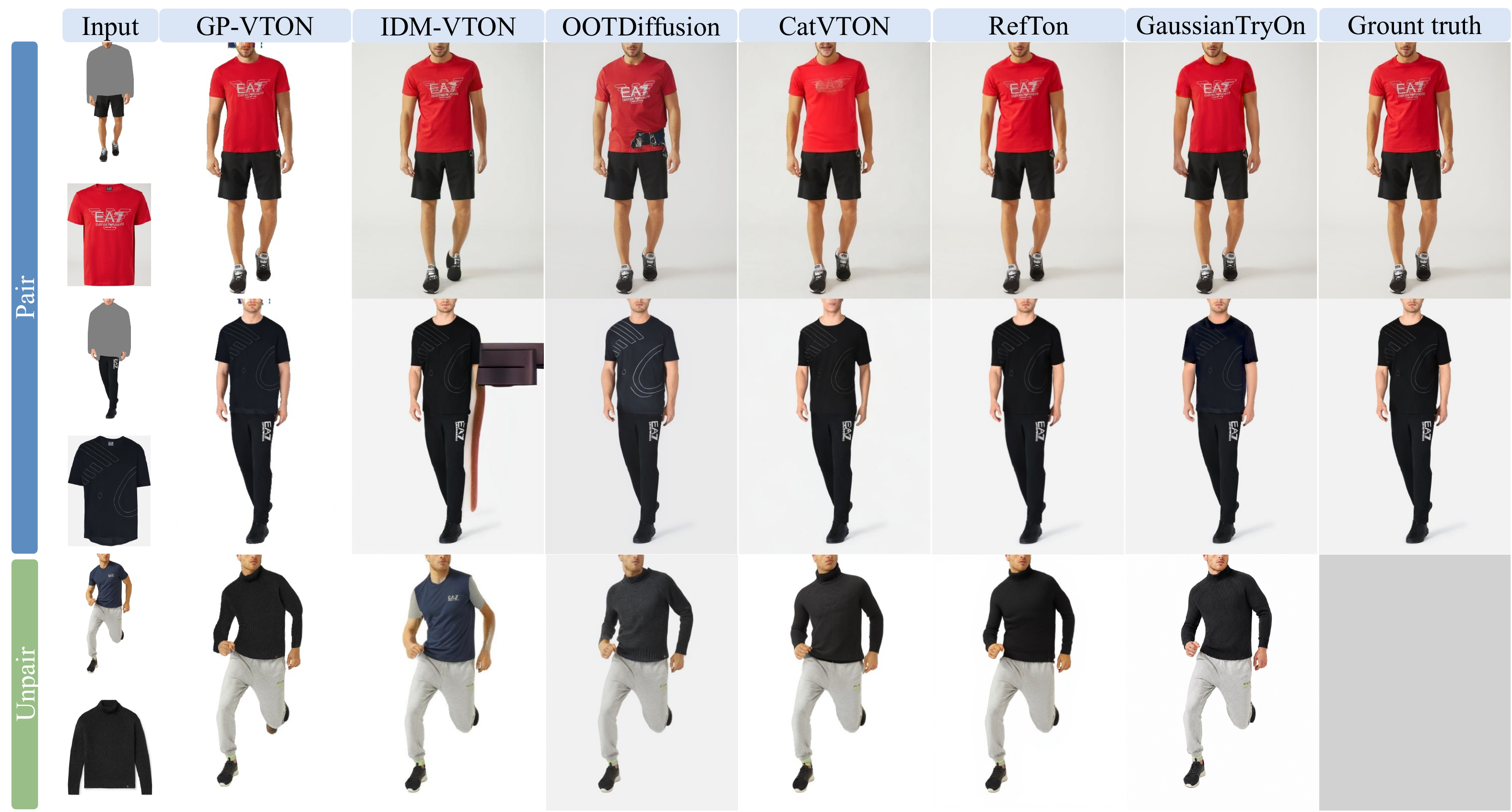}
    \caption{Qualitative comparison with VTON methods on the paired and unpaired settings of DressCode.}
    \label{fig:dresscode}
\end{figure}

\begin{table*}[t]
\small
\centering
\setlength{\tabcolsep}{0.5pt}
\begin{tabular}{l|cccc|cc|cccc|cc|ccc}
\toprule
\multirow{3}{*}{Method}
& \multicolumn{6}{c|}{VITON-HD}
& \multicolumn{6}{c|}{DressCode}
& \multicolumn{3}{c}{Efficiency} \\

\cmidrule(lr){2-7}
\cmidrule(lr){8-13}
\cmidrule(lr){14-16}

& \multicolumn{4}{c|}{Paired}
& \multicolumn{2}{c|}{Unpaired}
& \multicolumn{4}{c|}{Paired}
& \multicolumn{2}{c|}{Unpaired}
& \multirow{2}{*}{\shortstack{Inf.\\Time (s)$\downarrow$}}
& \multirow{2}{*}{\shortstack{Mem.\\(GiB)$\downarrow$}}
& \multirow{2}{*}{\shortstack{Params.\\(M)$\downarrow$}} \\

& SSIM$\uparrow$
& LPIPS$\downarrow$
& FID$\downarrow$
& KID$\downarrow$
& FID$\downarrow$
& KID$\downarrow$
& SSIM$\uparrow$
& LPIPS$\downarrow$
& FID$\downarrow$
& KID$\downarrow$
& FID$\downarrow$
& KID$\downarrow$
&
&
\\

\midrule

GP-VTON \citep{xie2023gp}
&0.870&0.078&12.72&3.94&17.84&4.31
&0.875&0.180&9.92&4.61&17.79&6.63
&\underline{0.53}&3.97&\textbf{125.32} \\

IDM-VTON \citep{choi2024improving}
&0.849&0.080&9.76&0.73&15.84&1.12
&0.879&0.056&6.82&2.92&9.55&4.32
&8.02&14.97&7,086.91 \\

OOTDiffusion \citep{xu2025ootdiffusion}
&0.877&0.090&12.81&0.82&16.96&1.21
&\underline{0.912}&0.045&4.20&1.37&11.22&2.72
&9.25&7.35&2,538.55 \\

CatVTON \citep{chong2025catvton}
&0.870&0.081&9.89&\underline{0.51}&15.29&1.17
&0.902&0.045&4.78&1.30&7.40&2.62
&4.00&\underline{2.23}&943.19 \\

RefTon+R \citep{li2026refton}\textsuperscript{\textdagger}
&\underline{0.879}&\textbf{0.069}&\textbf{8.69}&0.68&\textbf{14.43}&\underline{0.91}
&\textbf{0.918}&\textbf{0.031}&\textbf{2.94}&\textbf{0.95}&\textbf{5.07}&\underline{1.15}
&40.56&23.19&17,087.26 \\

\midrule

\rowcolor{rowcolor}
GaussianTryOn (\textbf{ours})
&\textbf{0.894}&\underline{0.076}&\underline{9.01}&\textbf{0.38}&\underline{14.54}&\textbf{0.65}
&0.906&\underline{0.041}&\underline{3.08}&\underline{1.14}&\underline{6.92}&\textbf{1.09}
&\textbf{0.36}&\textbf{1.65}&\underline{195.36}\\

\bottomrule
\end{tabular}

\begin{tablenotes}
\footnotesize
\item \textsuperscript{\textdagger} RefTon+R additionally uses a reference-person image during inference. It relies on reference images synthesized by Qwen2.5-VL \citep{bai2025qwen25vl} to build an expanded training set (about 104K image pairs), approximately $9\times$ larger than the VITON-HD used in our experiments.
\end{tablenotes}
\caption{Quantitative comparison on VITON-HD and DressCode together with inference efficiency. Best and second-best results are highlighted in \textbf{bold} and \underline{underline}, respectively.}
\label{tab:main_results}
\end{table*}

\subsection{Implementation Details}
\textbf{Datasets.} We evaluate our proposed method on two widely adopted high-resolution virtual try-on benchmarks: VITON-HD \citep{choi2021viton} and DressCode \citep{morelli2022dress}.
VITON-HD focuses on upper-body try-on, comprising 13,679 frontal-view person--garment pairs. The dataset is officially partitioned into 11,647 training pairs and 2,032 testing pairs, all at a native resolution of $1{,}024 \times 768$.
DressCode is a more diverse, multi-category benchmark containing 53,795 image pairs (15,366 upper-body, 8,951 lower-body, and 29,478 dresses) with the same 1,024$\times$768 resolution. For fair and efficient training, we resize all person images, garment images, and the corresponding auxiliary conditions to $512\times384$ for both training and inference.

\textbf{Network Training.}
We train GaussianTryOn for 80 epochs using AdamW on four NVIDIA RTX A6000 GPUs. The batch size is four per GPU, resulting in a batch size of 16. The initial learning rate is $2\times10^{-4}$ for both modules. A multistep schedule decays the learning rate by a factor of 0.3 at epochs 48 and 64. The local adversarial objective is activated with a warm-up rather than through a separate optimization stage. All images and auxiliary conditions are resized to $512\times384$. The coarse and fine Gaussian branches use patch sizes of $32\times32$ and $16\times16$, respectively, with 400 primitives per patch. Their overlap paddings are 8 and 6 pixels. The loss weights are $\lambda_1=1.5$, while $\lambda_2$ is set to 0.2. Our experiments are conducted with the random seed of 42.

\subsection{Comparisons with State-of-the-Art}

\textbf{Baselines.} We compare GaussianTryOn with five state-of-the-art virtual try-on methods, covering both warping-based and diffusion-based paradigms, including GP-VTON \citep{xie2023gp}, IDM-VTON \citep{choi2024improving}, OOTDiffusion \citep{xu2025ootdiffusion}, CatVTON \citep{chong2025catvton}, and RefTon \citep{li2026refton}.
For GP-VTON, IDM-VTON, OOTDiffusion, and CatVTON, we use the official implementations with their released pretrained models under the original evaluation protocol.
RefTon differs from conventional VTON methods in that its best-performing RefTon+R setting requires an additional reference image of another person wearing the target garment, providing richer appearance information beyond the standard person--garment input pair.

\textbf{Evaluation Metrics.} We employ four quantitative metrics to assess synthesis quality: structural similarity (SSIM) \citep{wang2004image}, LPIPS, Fréchet inception distance (FID) \citep{heusel2017gans}, and kernel inception distance (KID) \citep{binkowski2018demystifying}. For readability, all KID values are multiplied by 100.
We evaluate the models under two standard settings: paired and unpaired.
In the paired setting, the input garment is identical to the one the person is originally wearing, allowing us to evaluate reconstruction fidelity against the ground truth using all four metrics.
In the unpaired setting, where a person is dressed in a different reference garment, we assess the distribution-level visual realism using FID and KID.
We additionally evaluate computational efficiency using end-to-end inference time, peak GPU memory, and parameter count. Inference time denotes the mean processing time per image, including model inference and post-processing required by each method, while excluding model loading and final image writing. Peak GPU memory is measured as the maximum CUDA memory allocated during inference. Parameter count includes the model components retained and executed during per-image online inference.

\textbf{Quantitative Comparison.}
Table~\ref{tab:main_results} summarizes the quantitative comparison on VITON-HD and DressCode under both paired and unpaired settings. Overall, GaussianTryOn consistently achieves highly competitive performance across all benchmarks while requiring only the standard person--garment input pair. On VITON-HD, GaussianTryOn achieves the best paired SSIM (0.894) and paired/unpaired KID (0.38/0.65), while obtaining the second-best paired and unpaired FID (9.01/14.54), surpassed only by RefTon+R. Compared with all other methods using the standard VTON inputs, GaussianTryOn consistently achieves the strongest distribution-level performance, indicating more realistic image synthesis and better preservation of garment appearance. On DressCode, GaussianTryOn ranks second only to RefTon+R on most quantitative metrics, achieving the best performance among all standard-input methods, including paired FID/KID of 3.08/1.14, unpaired FID of 6.92, unpaired KID of 1.09, and paired LPIPS of 0.041. Considering the larger appearance variations and clothing categories in DressCode, these results further demonstrate the robustness and generalization capability of the proposed geometry-scaffolded rendering framework.

\textbf{Efficiency Comparison.}
As shown in Table~\ref{tab:main_results}, diffusion-based methods require iterative denoising and therefore exhibit substantially higher inference latency than feed-forward pipelines. CatVTON requires 4.00 seconds per image, while OOTDiffusion takes 9.25 seconds. RefTon exhibits the highest computational cost, with an inference latency of 40.56 seconds, a peak allocated GPU memory of 23.19 GiB, and 17,087.26 million parameters. In contrast, GP-VTON requires only 0.53 seconds per image, demonstrating the efficiency of feed-forward generation. GaussianTryOn achieves an end-to-end latency of 0.36 seconds, a peak allocated memory of 1.65 GiB, and contains 195.36 million parameters during inference. These results demonstrate that GaussianTryOn provides a favorable balance between synthesis quality and computational efficiency across both datasets.

\textbf{Qualitative Comparison.}
Figures \ref{fig:vitonhd} and \ref{fig:dresscode} present qualitative comparisons on VITON-HD and DressCode. Diffusion-based methods often generate visually plausible but texture-inconsistent garments, while warping-based methods are prone to local distortions around sleeves, necklines, and garment--body boundaries. In contrast, GaussianTryOn faithfully preserves garment structures and fine-grained textures while producing cleaner transitions between garments and surrounding body regions. These visual results are consistent with the quantitative improvements and demonstrate the effectiveness of the proposed geometry-scaffolded Gaussian rendering framework under both settings.

\begin{figure}[t]
    \centering
    \includegraphics[width=1\linewidth]{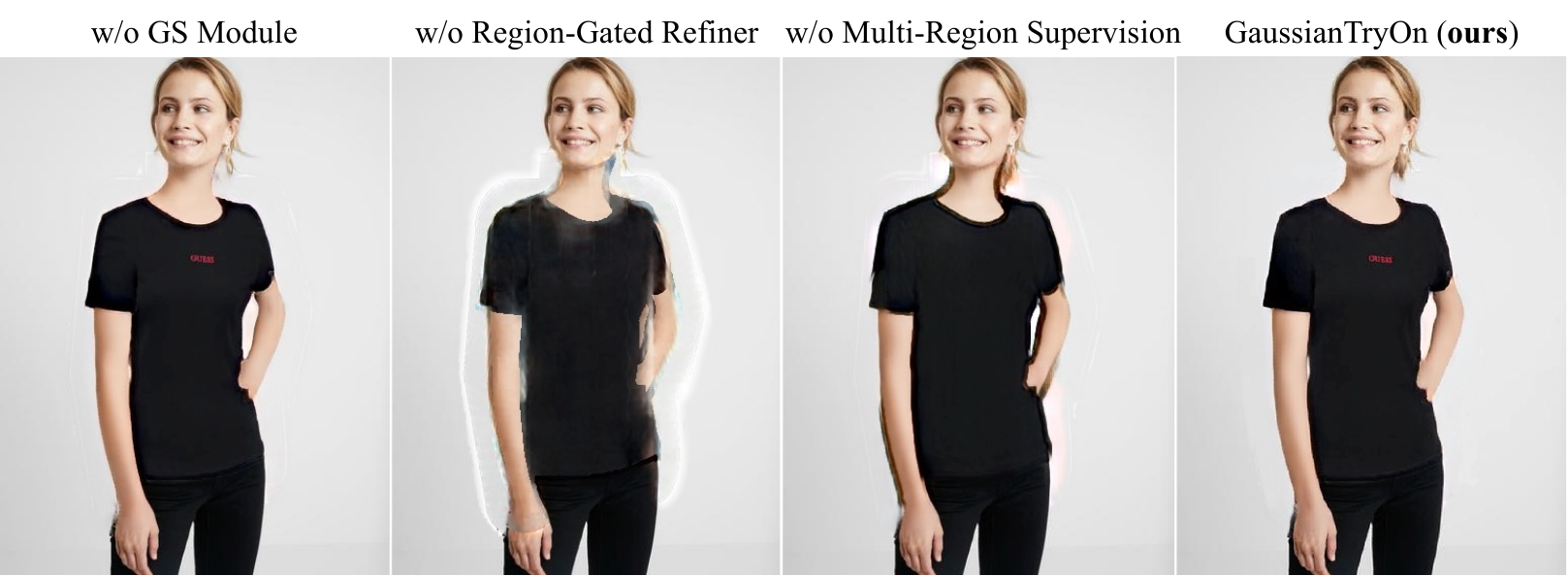}
    \caption{Qualitative comparison of generated samples under different module configurations on VITON-HD.}
    \label{fig:abl}
\end{figure}

\subsection{Ablation Study}
We conduct ablation studies on VITON-HD to validate the proposed modules and training objectives.

\textbf{Effectiveness of the 2D GS Module.}
We remove the GS module and feed the coarse scaffold $\mathbf{I}_{\text{coarse}}$ directly into the region-gated refiner. SSIM drops from $0.894$ to $0.853$ and FID rises from $9.01$ to $15.67$ (Table~\ref{tab:ablation}). Without GS, the refiner leaves visible misalignments around hands and sleeves (Fig.~\ref{fig:abl}).

\textbf{Parameter-Matched Dense Baseline.}
The 2D GS and dense variants use the same refiner, batch size, and training steps, with 27,332K and 27,304K parameters, respectively (a 0.102\% difference). On VITON-HD, 2D GS outperforms the dense variant on all four metrics (Table~\ref{tab:ablation}).

\textbf{Effectiveness of Region-Gated Refiner.}
We evaluate the refinement stage using the \textit{w/o Region-Gated Refiner} variant, in which the refiner is removed during both training and inference. The Gaussian-rendered prediction $\mathbf{I}_{\text{gs}}$ is directly regarded as the final output. As shown in Table~\ref{tab:ablation}, this variant causes the largest performance degradation, with SSIM dropping from $0.894$ to $0.795$ and FID increasing from $9.01$ to $24.64$. Qualitatively, Fig. \ref{fig:abl} shows obvious discontinuities between the synthesized garment region and the surrounding background, together with residual artifacts around garment boundaries. This confirms that Gaussian rendering alone cannot fully recover high-frequency details or eliminate local rendering artifacts, while the proposed refiner effectively improves local realism and garment--body transitions.

\textbf{Effectiveness of Multi-Region Supervision.}
We remove the complete region-aware mechanism while preserving the overall network architecture. Specifically, all region-derived conditioning masks are replaced by the unified generation mask $\mathbf{M}_{\text{gen}}$, and the region-aware supervision is disabled. As reported in Table~\ref{tab:ablation}, this modification decreases SSIM from $0.894$ to $0.842$ and increases FID from $9.01$ to $16.89$. As shown in Fig. \ref{fig:abl}, removing multi-region supervision results in blurred garment textures and less coherent garment boundaries. Without functionally specialized regions, texture preservation, boundary regularization, neighboring-body completion, and context cleanup are optimized over the same undifferentiated area, leading to inferior visual quality.

\textbf{Effectiveness of Training Objectives.}
We further evaluate each training objective by removing one loss term while keeping all other settings unchanged. As shown in Table~\ref{tab:ablation}, removing any loss consistently degrades performance, confirming that the proposed objectives are complementary. Specifically, removing $\mathcal{L}_{\mathrm{gs}}$ increases FID from $9.01$ to $11.67$, indicating that direct supervision is important for optimizing the Gaussian-rendered prediction. Removing $\mathcal{L}_{\mathrm{perc}}$ causes substantial degradation, increasing FID to $14.89$, which highlights its role in preserving garment textures and overall visual fidelity. Removing $\mathcal{L}_{\mathrm{adv}}$ also degrades performance, increasing FID to $12.82$, suggesting that adversarial supervision mainly improves high-frequency details and image realism.

\begin{table}[t]
\centering
\small
\setlength{\tabcolsep}{3pt}
\begin{tabular}{l|cccc}
\toprule
Variant & SSIM$\uparrow$ & LPIPS$\downarrow$ & FID$\downarrow$ & KID$\downarrow$ \\
\midrule

w/o GS Module
&0.853&0.096&15.67&1.37\\

Dense (parameter-matched)
&0.875&0.080&10.63&0.55\\

w/o Region-Gated Refiner
&0.795&0.165&24.64&2.10\\

w/o Multi-Region Supervision
&0.842&0.102&16.89&1.92\\

\midrule

w/o $\mathcal{L}_{\mathrm{gs}}$
&0.858&0.086&11.67&0.97\\

w/o $\mathcal{L}_{\mathrm{perc}}$
&0.842&0.102&14.89&1.52\\

w/o $\mathcal{L}_{\mathrm{adv}}$
&0.886
&0.109
&12.82
&0.86\\

\midrule
\rowcolor{rowcolor}
GaussianTryOn (\textbf{ours})
&\textbf{0.894}
&\textbf{0.076}
&\textbf{9.01}
&\textbf{0.38}\\

\bottomrule
\end{tabular}
\caption{Quantitative results under different module configurations and training objectives on VITON-HD.}
\label{tab:ablation}
\end{table}

\section{Conclusion}

In this work, we presented GaussianTryOn, a geometry-scaffolded render-and-refine framework that introduces 2D Gaussian splatting into image-based virtual try-on. Leveraging a warped-garment scaffold as structural guidance, the framework progressively corrects garment appearance through Gaussian rendering and improves local details with a lightweight region-gated refiner. Multi-region supervision further enables region-specific optimization, leading to more faithful garment transfer and cleaner synthesis. Extensive experiments demonstrate that GaussianTryOn achieves quantitative and qualitative performance while balancing garment fidelity, person consistency, and rendering efficiency.

\section*{Acknowledgments}

This work was supported in part by the National Natural Science Foundation of China (Grant Nos.~62376186 and 62636008); the Shenzhen Science and Technology Program (Grant Nos.~JCYJ20240813104843058 and SYSPG20241211173609009); the Guangdong Province Higher Education Research and Reform Project (YueJiaoGaoHan(2024) No.~9 (1227)); the Guangdong Province General Colleges and Universities Innovation Team Project (Grant No.~2022KCXTD038); and the Tianjin Natural Science Foundation (Grant No.~26JCQNJC00130).

\FloatBarrier


\begin{thebibliography}{38}
\providecommand{\natexlab}[1]{#1}

\bibitem[{Bai et~al.(2025)Bai, Chen, Liu, Wang et~al.}]{bai2025qwen25vl}
Bai, S.; Chen, K.; Liu, X.; Wang, J.; et~al. 2025.
\newblock Qwen2.5-VL Technical Report.
\newblock \emph{arXiv}, 1--10.

\bibitem[{Bi{\'n}kowski et~al.(2018)Bi{\'n}kowski, Sutherland, Arbel, and Gretton}]{binkowski2018demystifying}
Bi{\'n}kowski, M.; Sutherland, D.~J.; Arbel, M.; and Gretton, A. 2018.
\newblock Demystifying {MMD GANs}.
\newblock In \emph{Proc. ICLR}, 1--36.

\bibitem[{Chen et~al.(2024)Chen, Huang, Huang, Ge, and Shao}]{chen2024gaussianvton}
Chen, H.; Huang, Y.; Huang, H.; Ge, X.; and Shao, D. 2024.
\newblock {GaussianVTON}: {3D} human virtual try-on via multi-stage Gaussian splatting editing with image prompting.
\newblock \emph{arXiv}.

\bibitem[{Choi et~al.(2021)Choi, Park, Lee, and Choo}]{choi2021viton}
Choi, S.; Park, S.; Lee, M.; and Choo, J. 2021.
\newblock {VITON-HD}: High-resolution virtual try-on via misalignment-aware normalization.
\newblock In \emph{Proc. CVPR}, 14131--14140.

\bibitem[{Choi et~al.(2024)Choi, Kwak, Lee, Choi, and Shin}]{choi2024improving}
Choi, Y.; Kwak, S.; Lee, K.; Choi, H.; and Shin, J. 2024.
\newblock Improving diffusion models for authentic virtual try-on in the wild.
\newblock In \emph{Proc. ECCV}, 206--235.

\bibitem[{Chong et~al.(2025)Chong, Dong, Li, Zhang, Zhang, Zhang, Zhao, Jiang, and Liang}]{chong2025catvton}
Chong, Z.; Dong, X.; Li, H.; Zhang, S.; Zhang, W.; Zhang, X.; Zhao, H.; Jiang, D.; and Liang, X. 2025.
\newblock {CatVTON}: Concatenation is all you need for virtual try-on with diffusion models.
\newblock In \emph{Proc. ICLR}, 1--16.

\bibitem[{Chopra et~al.(2021)Chopra, Jain, Hemani, and Krishnamurthy}]{chopra2021zflow}
Chopra, A.; Jain, R.; Hemani, M.; and Krishnamurthy, B. 2021.
\newblock Zflow: Gated appearance flow-based virtual try-on with 3d priors.
\newblock In \emph{Proc. ICCV}, 5433--5442.

\bibitem[{Fele et~al.(2022)Fele, Lampe, Peer, and Struc}]{fele2022c}
Fele, B.; Lampe, A.; Peer, P.; and Struc, V. 2022.
\newblock C-vton: Context-driven image-based virtual try-on network.
\newblock In \emph{Proc. WACV}, 3144--3153.

\bibitem[{Ge et~al.(2021)Ge, Song, Zhang, Ge, Liu, and Luo}]{ge2021parser}
Ge, Y.; Song, Y.; Zhang, R.; Ge, C.; Liu, W.; and Luo, P. 2021.
\newblock Parser-free virtual try-on via distilling appearance flows.
\newblock In \emph{Proc. CVPR}, 8485--8493.

\bibitem[{Gou et~al.(2023)Gou, Sun, Zhang, Si, Qian, and Zhang}]{gou2023taming}
Gou, J.; Sun, S.; Zhang, J.; Si, J.; Qian, C.; and Zhang, L. 2023.
\newblock Taming the power of diffusion models for high-quality virtual try-on with appearance flow.
\newblock In \emph{Proc. ACM MM}, 7599--7607.

\bibitem[{Han et~al.(2019)Han, Huang, Hu, and Scott}]{han2019clothflow}
Han, X.; Huang, W.; Hu, X.; and Scott, M. 2019.
\newblock Clothflow: A flow-based model for clothed person generation.
\newblock In \emph{Proc. ICCV}, 10470--10479.

\bibitem[{Han et~al.(2018)Han, Wu, Wu, Yu, and Davis}]{han2018viton}
Han, X.; Wu, Z.; Wu, Z.; Yu, R.; and Davis, L.~S. 2018.
\newblock Viton: An image-based virtual try-on network.
\newblock In \emph{Proc. CVPR}, 7543--7552.

\bibitem[{He, Song, and Xiang(2022)}]{he2022style}
He, S.; Song, Y.-Z.; and Xiang, T. 2022.
\newblock Style-based global appearance flow for virtual try-on.
\newblock In \emph{Proc. CVPR}, 3470--3479.

\bibitem[{He et~al.(2025)He, Ning, Qin, Wang, Yang, Lin, and Li}]{he2025vton}
He, Z.; Ning, Y.; Qin, Y.; Wang, G.; Yang, S.; Lin, L.; and Li, G. 2025.
\newblock {VTON 360}: High-fidelity virtual try-on from any viewing direction.
\newblock In \emph{Proc. CVPR}, 26388--26398.

\bibitem[{Heusel et~al.(2017)Heusel, Ramsauer, Unterthiner, Nessler, and Hochreiter}]{heusel2017gans}
Heusel, M.; Ramsauer, H.; Unterthiner, T.; Nessler, B.; and Hochreiter, S. 2017.
\newblock {GANs} trained by a two time-scale update rule converge to a local Nash equilibrium.
\newblock In \emph{Proc. NeurIPS}, 6626--6637.

\bibitem[{Huang et~al.(2024)Huang, Yu, Chen, Geiger, and Gao}]{huang20242d}
Huang, B.; Yu, Z.; Chen, A.; Geiger, A.; and Gao, S. 2024.
\newblock {2D} Gaussian Splatting for Geometrically Accurate Radiance Fields.
\newblock In \emph{Proc. ACM SIGGRAPH}, 1--11.

\bibitem[{Isola et~al.(2017)Isola, Zhu, Zhou, and Efros}]{isola2017image}
Isola, P.; Zhu, J.-Y.; Zhou, T.; and Efros, A.~A. 2017.
\newblock Image-to-image translation with conditional adversarial networks.
\newblock In \emph{Proc. CVPR}, 1125--1134.

\bibitem[{Kerbl et~al.(2023)Kerbl, Kopanas, Leimk{\"u}hler, and Drettakis}]{kerbl20233d}
Kerbl, B.; Kopanas, G.; Leimk{\"u}hler, T.; and Drettakis, G. 2023.
\newblock {3D} Gaussian Splatting for Real-Time Radiance Field Rendering.
\newblock \emph{ACM Transactions on Graphics}, 1--14.

\bibitem[{Kim et~al.(2024)Kim, Gu, Park, Park, and Choo}]{kim2024stableviton}
Kim, J.; Gu, G.; Park, M.; Park, S.; and Choo, J. 2024.
\newblock {StableVITON}: Learning semantic correspondence with latent diffusion model for virtual try-on.
\newblock In \emph{Proc. CVPR}, 8176--8185.

\balance
\bibitem[{Li et~al.(2025)Li, Chen, Li, and Lu}]{li20252d}
Li, H.; Chen, C.; Li, X.; and Lu, G. 2025.
\newblock {2D} Gaussian Splatting with Semantic Alignment for Image Inpainting.
\newblock \emph{arXiv}, 1--15.

\bibitem[{Li et~al.(2026)Li, Gong, Liu, Wang, Jiang, Wu, Cheng, Ma, Leng, and Yin}]{li2026refton}
Li, L.; Gong, Y.; Liu, S.; Wang, Z.; Jiang, D.; Wu, L.; Cheng, B.; Ma, Y.; Leng, D.; and Yin, Y. 2026.
\newblock {RefTon}: Reference person shot assist virtual Try-on.
\newblock In \emph{Proc. CVPR}, 14915--14925.

\bibitem[{Li, Shih, and Plummer(2025)}]{li2025enhancing}
Li, N.; Shih, K.~J.; and Plummer, B.~A. 2025.
\newblock Enhancing Virtual Try-On with Synthetic Pairs and Error-Aware Noise Scheduling.
\newblock In \emph{Proc. CVPR}, 21238--21247.

\bibitem[{Morelli et~al.(2023)Morelli, Baldrati, Cartella, Cornia, Bertini, and Cucchiara}]{morelli2023ladi}
Morelli, D.; Baldrati, A.; Cartella, G.; Cornia, M.; Bertini, M.; and Cucchiara, R. 2023.
\newblock {LaDI-VTON}: Latent diffusion textual-inversion enhanced virtual try-on.
\newblock In \emph{Proc. ACM MM}, 8580--8589.

\bibitem[{Morelli et~al.(2022)Morelli, Fincato, Cornia, Landi, Cesari, and Cucchiara}]{morelli2022dress}
Morelli, D.; Fincato, M.; Cornia, M.; Landi, F.; Cesari, F.; and Cucchiara, R. 2022.
\newblock {Dress Code}: High-resolution multi-category virtual try-on.
\newblock In \emph{Proc. CVPR}, 2231--2235.

\bibitem[{Song, Meng, and Ermon(2021)}]{song2021denoising}
Song, J.; Meng, C.; and Ermon, S. 2021.
\newblock Denoising diffusion implicit models.
\newblock In \emph{Proc. ICLR}, 1--22.

\bibitem[{Waczy{\'n}ska et~al.(2024)Waczy{\'n}ska, Szczepanik, Borycki, Tadeja, Bohn{\'e}, and Spurek}]{waczynska2024mirage}
Waczy{\'n}ska, J.; Szczepanik, T.; Borycki, P.; Tadeja, S.; Bohn{\'e}, T.; and Spurek, P. 2024.
\newblock Mirage: Editable 2d images using gaussian splatting.
\newblock \emph{arXiv}, 1--15.

\bibitem[{Wang et~al.(2018)Wang, Zheng, Liang, Chen, Lin, and Yang}]{wang2018toward}
Wang, B.; Zheng, H.; Liang, X.; Chen, Y.; Lin, L.; and Yang, M. 2018.
\newblock Toward characteristic-preserving image-based virtual try-on network.
\newblock In \emph{Proc. ECCV}, 589--604.

\bibitem[{Wang et~al.(2004)Wang, Bovik, Sheikh, and Simoncelli}]{wang2004image}
Wang, Z.; Bovik, A.~C.; Sheikh, H.~R.; and Simoncelli, E.~P. 2004.
\newblock Image quality assessment: from error visibility to structural similarity.
\newblock \emph{IEEE Trans. Image Process.}, 600--612.

\bibitem[{Xie et~al.(2023)Xie, Huang, Dong, Zhao, Dong, Zhang, Zhu, and Liang}]{xie2023gp}
Xie, Z.; Huang, Z.; Dong, X.; Zhao, F.; Dong, H.; Zhang, X.; Zhu, F.; and Liang, X. 2023.
\newblock {GP-VTON}: Towards general purpose virtual try-on via collaborative local-flow global-parsing learning.
\newblock In \emph{Proc. CVPR}, 23550--23559.

\bibitem[{Xu et~al.(2025)Xu, Gu, Chen, and Chen}]{xu2025ootdiffusion}
Xu, Y.; Gu, T.; Chen, W.; and Chen, A. 2025.
\newblock {OOTDiffusion}: Outfitting fusion based latent diffusion for controllable virtual try-on.
\newblock In \emph{Proc. AAAI}, 8996--9004.

\bibitem[{Yang et~al.(2020)Yang, Zhang, Guo, Liu, Zuo, and Luo}]{yang2020towards}
Yang, H.; Zhang, R.; Guo, X.; Liu, W.; Zuo, W.; and Luo, P. 2020.
\newblock Towards photo-realistic virtual try-on by adaptively generating-preserving image content.
\newblock In \emph{Proc. CVPR}, 7850--7859.

\bibitem[{Yang et~al.(2024)Yang, Ding, Hong, Huang, Tao, and Xu}]{yang2024texture}
Yang, X.; Ding, C.; Hong, Z.; Huang, J.; Tao, J.; and Xu, X. 2024.
\newblock Texture-preserving diffusion models for high-fidelity virtual try-on.
\newblock In \emph{Proc. CVPR}, 7017--7026.

\bibitem[{Zeng et~al.(2024)Zeng, Song, Nie, Tian, Wang, and Liu}]{zeng2024cat}
Zeng, J.; Song, D.; Nie, W.; Tian, H.; Wang, T.; and Liu, A.-A. 2024.
\newblock {CAT-DM}: Controllable accelerated virtual try-on with diffusion model.
\newblock In \emph{Proc. CVPR}, 8372--8382.

\bibitem[{Zhang et~al.(2018)Zhang, Isola, Efros, Shechtman, and Wang}]{zhang2018unreasonable}
Zhang, R.; Isola, P.; Efros, A.~A.; Shechtman, E.; and Wang, O. 2018.
\newblock The unreasonable effectiveness of deep features as a perceptual metric.
\newblock In \emph{Proc. CVPR}, 586--595.

\bibitem[{Zhang et~al.(2024)Zhang, Ge, Xu, He, Wang, Qin, Lu, Geng, and Zhang}]{zhang2024gaussianimage}
Zhang, X.; Ge, X.; Xu, T.; He, D.; Wang, Y.; Qin, H.; Lu, G.; Geng, J.; and Zhang, J. 2024.
\newblock {GaussianImage}: 1000 {FPS} image representation and compression by {2D} Gaussian splatting.
\newblock In \emph{Proc. ECCV}, 327--345.

\bibitem[{Zhang et~al.(2025)Zhang, Song, Zhan, Chang, Zeng, Chen, Luo, and Liu}]{zhang2025boow}
Zhang, X.; Song, D.; Zhan, P.; Chang, T.; Zeng, J.; Chen, Q.; Luo, W.; and Liu, A.-A. 2025.
\newblock Boow-vton: Boosting in-the-wild virtual try-on via mask-free pseudo data training.
\newblock In \emph{Proc. CVPR}, 26399--26408.

\bibitem[{Zhu et~al.(2025)Zhu, Lin, Chen, Zhang, Jin, Wang, and Yu}]{zhu2025large}
Zhu, L.; Lin, G.; Chen, J.; Zhang, X.; Jin, Z.; Wang, Z.; and Yu, L. 2025.
\newblock Large images are Gaussians: High-quality large image representation with levels of 2D Gaussian splatting.
\newblock In \emph{Proc. AAAI}, 10977--10985.

\bibitem[{Zhu et~al.(2023)Zhu, Yang, Zhu, Reda, Chan, Saharia, Norouzi, and Kemelmacher-Shlizerman}]{zhu2023tryondiffusion}
Zhu, L.; Yang, D.; Zhu, T.; Reda, F.; Chan, W.; Saharia, C.; Norouzi, M.; and Kemelmacher-Shlizerman, I. 2023.
\newblock Tryondiffusion: A tale of two unets.
\newblock In \emph{Proc. CVPR}, 4606--4615.

\end{thebibliography}
\end{document}